\documentclass[letterpaper, 10 pt, conference]{ieeeconf}  

\usepackage{cite}
\usepackage{graphicx}
\usepackage{booktabs}
\usepackage{tabularx}
\usepackage{amsmath}
\usepackage{amssymb}
\usepackage{pifont}
\usepackage[table]{xcolor}

\definecolor{bestcell}{RGB}{252,211,177}
\definecolor{secondcell}{RGB}{217,217,217}
\newcommand{\best}[1]{\cellcolor{bestcell}#1}
\newcommand{\second}[1]{\cellcolor{secondcell}#1}
\DeclareRobustCommand{\bestlegend}{\colorbox{bestcell}{\strut\hspace{0.8em}}}
\DeclareRobustCommand{\secondlegend}{\colorbox{secondcell}{\strut\hspace{0.8em}}}

\title{\LARGE \bf
ROS-EVS: Reliable Off-Trajectory Supervision for Extrapolative View Synthesis for Autonomous Driving
}

\author{%
\authorblockN{Miaoxin Shen\textsuperscript{1,2,3},
Yunong Mao\textsuperscript{1,2,4},
and Lei He\textsuperscript{1,2,*}}
\authorblockA{\small
\textsuperscript{1}School of Vehicle and Mobility, Tsinghua University, Beijing 100084, China\\
\textsuperscript{2}State Key Laboratory of Intelligent Green Vehicle and Mobility, Tsinghua University, Beijing 100084, China\\
\textsuperscript{3}University of Chinese Academy of Sciences, Beijing, China\quad
\textsuperscript{4}Inner Mongolia University, Hohhot, China\\
\textsuperscript{*}Corresponding author: Lei He (helei2023@tsinghua.edu.cn)
}}

\begin{document}

\maketitle
\thispagestyle{empty}
\pagestyle{empty}

\begin{abstract}

Extrapolative view synthesis (EVS) is essential for closed-loop autonomous driving training and evaluation, yet reliable off-trajectory rendering remains challenging due to geometric inaccuracies and viewpoint-dependent visibility changes beyond the recorded trajectory. Existing methods attempt to improve extrapolative rendering with LiDAR constraints, depth priors, or pseudo-view supervision. However, the problem remains fundamentally unresolved: sparse and inconsistent source geometry fails to provide the reliable geometric support required under viewpoint displacement, while visibility changes further induce supervision errors and occlusion artifacts. To tackle these limitations, we propose \textbf{Reliable Off-Trajectory Supervision for Extrapolative View Synthesis (ROS-EVS)}, a framework that addresses both unreliable source geometry and visibility-inconsistent supervision. It establishes reliable geometry through complementary Gaussian seeding and selective depth calibration, then generates off-trajectory supervision with boundary-preserving surfaces and target-view visibility reasoning, enabling robust extrapolative rendering beyond the recorded trajectory. Our method achieves state-of-the-art (SOTA) extrapolation performance on Waymo and CARLA across both quantitative and qualitative evaluations, consistently outperforming the evaluated publicly reproducible baselines and achieving the best overall extrapolation performance, demonstrating the effectiveness of ROS-EVS for robust off-trajectory view synthesis.

\end{abstract}

\section{Introduction}

Extrapolative view synthesis (EVS) is a critical capability for closed-loop autonomous driving simulation, as it enables models to synthesize reliable observations when the ego vehicle deviates from recorded trajectories during maneuvers such as lane changes, obstacle avoidance, and overtaking~\cite{hugsim}. Classic driving-scene reconstruction methods~\cite{drivinggaussian,streetgaussians,pvg,omnire,splatad} achieve high-quality reconstruction and view interpolation through explicit Gaussian representations, static--dynamic decomposition, and camera--LiDAR fusion, but are primarily optimized along recorded trajectories. Nevertheless, their geometric reliability degrades rapidly as the target viewpoint moves beyond the recorded trajectory. Recently, methods such as LidaRF~\cite{lidarf}, FlexDrive~\cite{flexdrive}, and LiDAR-EVS~\cite{lidarevs} have introduced LiDAR constraints, depth priors, or pseudo-view supervision to improve off-trajectory rendering.

\begin{figure*}[!t]
\centering
\includegraphics[width=\textwidth]{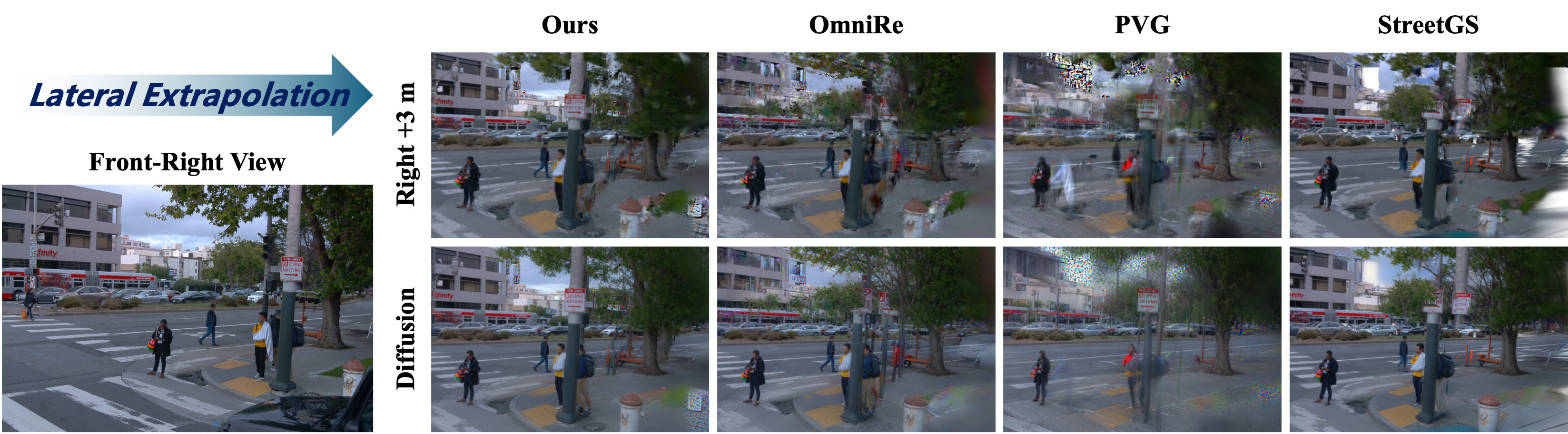}
\caption{Lateral extrapolation on Waymo scene 114 at a $3$~m right offset. The left panel shows the on-trajectory reference view. On the right, ROS-EVS is compared with OmniRe, PVG, and Street Gaussians: the top row shows the original shifted-view renderings, while the bottom row applies the same DiFix-based single-step refinement module~\cite{difix3d}, following the DGGT implementation~\cite{dggt}, to all methods.}
\label{fig:teaser}
\end{figure*}

Despite these advances, reliable EVS remains challenging. Existing methods broadly follow geometry-based and generative paradigms, with recent approaches also combining both. Geometry-based methods~\cite{lidarf,vegs,lidarevs,flexdrive} strengthen scene geometry using LiDAR or depth priors and often derive off-trajectory supervision through geometric reprojection. Their reliability, however, is limited by sparse or inconsistent source geometry and viewpoint-dependent visibility changes during reprojection, leading to holes, boundary artifacts, and incorrect occlusions. Generative and hybrid methods~\cite{drivedreamer4d,recondreamer,recondreamerpp,freesim,streetcrafter,freevs,drivex,rgegs,lidarpainter,geoevs} leverage generative priors to synthesize unobserved views, but maintaining geometric consistency under large viewpoint displacement remains challenging. More generally, severe geometric distortions introduced during extrapolation can remain difficult to recover even with diffusion-based refinement (Fig.~\ref{fig:teaser}). Therefore, reliable EVS requires both trustworthy source geometry and visibility-consistent extrapolated-view supervision.

To tackle these limitations, we propose \textbf{R}eliable \textbf{O}ff-Trajectory \textbf{S}upervision for \textbf{E}xtrapolative \textbf{V}iew \textbf{S}ynthesis (\textbf{ROS-EVS}), a unified framework for reliable rendering beyond recorded trajectories. Inspired by the complementary properties of LiDAR and visual geometry, we introduce Complementary Gaussian Seeding (Co-Seed), which uses importance-sampled visual geometry for dense static-scene coverage and multi-frame LiDAR or parametric geometry for reliable dynamic modeling. Since visual geometry remains locally biased and cross-view inconsistent, Reliable Depth Calibration (RDC) further localizes unreliable regions with LiDAR residuals and selectively corrects them under symmetric multi-view constraints.

Furthermore, to address the depth-boundary artifacts and source-to-target visibility mismatch of existing reprojection-based supervision, we introduce Surface-Guided Extrapolated Supervision (SurfGuide). SurfGuide constructs boundary-preserving surfaces and explicitly resolves visibility in the target view, generating geometrically consistent RGB-D supervision for off-trajectory viewpoints. Combined with observed-view supervision, this reliable supervision enables more robust extrapolative optimization beyond the recorded trajectory while preserving observed-view reconstruction quality.

We evaluate ROS-EVS on the Waymo Open Dataset~\cite{waymo} and a synchronized CARLA benchmark with ground-truth target views at lateral offsets of 1, 2, and 3 m. ROS-EVS achieves state-of-the-art(SOTA) extrapolation performance across both quantitative and qualitative evaluations among the evaluated publicly reproducible reconstruction baselines, ranking first at all six direction--distance settings on CARLA while maintaining strong observed-view reconstruction, demonstrating the effectiveness of our reliable off-trajectory supervision framework.

Our main contributions are as follows:
\begin{itemize}
    \item We propose \textbf{ROS-EVS}, a unified geometry-to-supervision framework that establishes reliable source geometry and converts it into visibility-consistent off-trajectory supervision beyond recorded trajectories.

    \item We develop Co-Seed for complementary Gaussian seeding, RDC for selective depth calibration under metric and multi-view constraints, and SurfGuide for boundary-preserving, visibility-consistent extrapolated-view supervision.

    \item Experiments on Waymo and CARLA demonstrate state-of-the-art extrapolation performance across both quantitative and qualitative evaluations among the evaluated publicly reproducible reconstruction baselines, with ROS-EVS achieving the best overall off-trajectory rendering performance while maintaining strong observed-view reconstruction.
\end{itemize}

\section{Related Work}
\label{sec:related_work}

\subsection{3DGS for Driving Scene Reconstruction}

3D Gaussian Splatting (3DGS)~\cite{gsplat3d} provides an efficient explicit representation for high-quality, real-time rendering. PVG~\cite{pvg}, DrivingGaussian~\cite{drivinggaussian}, Street Gaussians~\cite{streetgaussians}, HUGS~\cite{hugs}, and OmniRe~\cite{omnire} improve the reconstruction of complex driving environments through temporal modeling, static--dynamic decomposition, and object-centric representations. DeSiRe-GS~\cite{desiregs}, B{\'e}zierGS~\cite{beziergs}, AD-GS~\cite{adgs}, and SplatAD~\cite{splatad} further improve motion modeling and multimodal reconstruction, while DrivingForward~\cite{drivingforward}, DrivingRecon~\cite{drivingrecon}, ReconDrive~\cite{recondrive}, StreetForward~\cite{streetforward}, Instant NuRec~\cite{instantnurec}, and DGGT~\cite{dggt} explore feed-forward reconstruction to improve generalization and efficiency. These methods perform well for scene reconstruction and view interpolation along or near the recorded trajectory, but depend primarily on observations from the training cameras. As the target viewpoint moves farther away, missing observations and changing visibility degrade reconstruction quality, motivating research on extrapolative view synthesis~\cite{lidarf,flexdrive,lidarevs}.

\begin{figure*}[t]
\centering
\includegraphics[width=\textwidth]{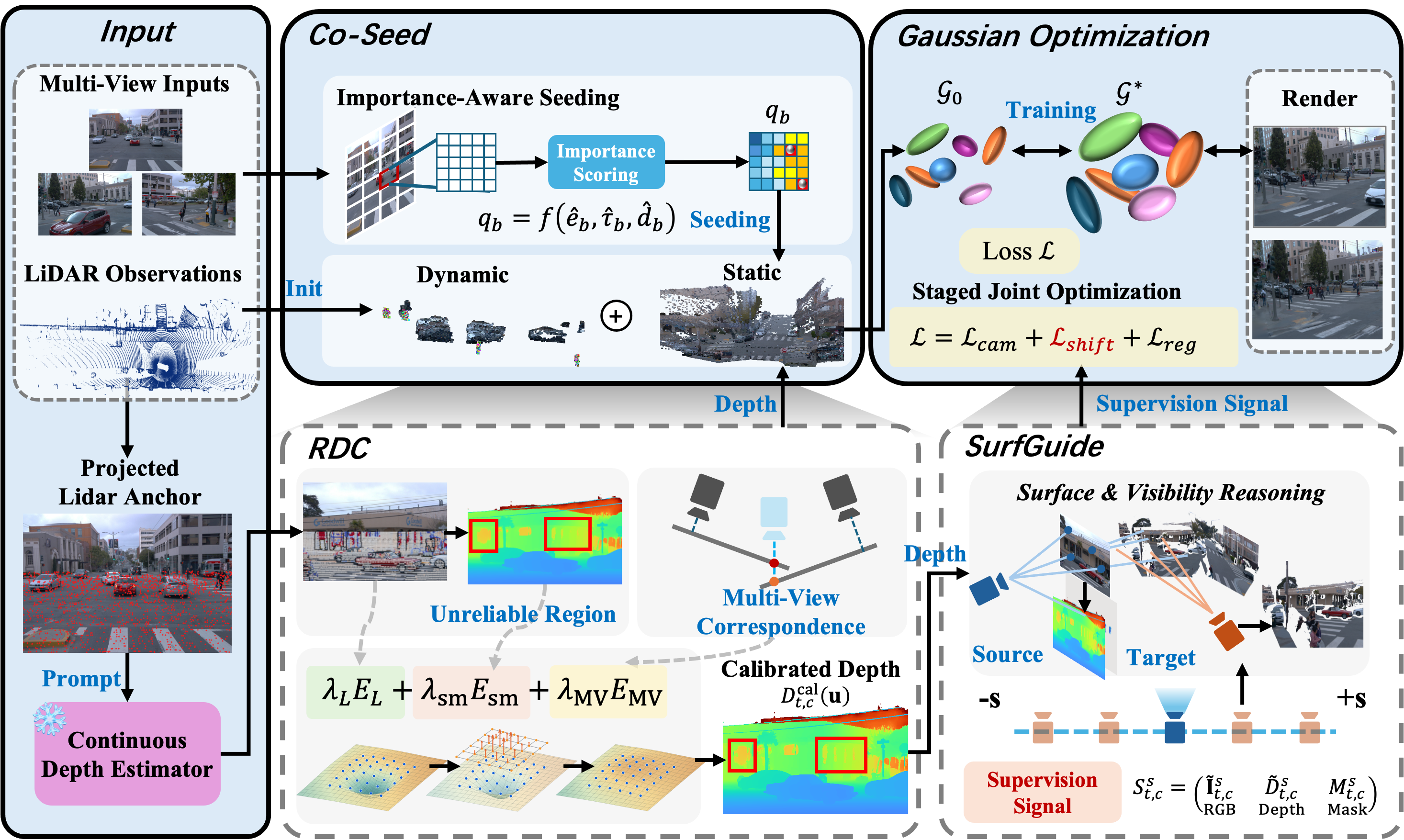}
\caption{Overview of ROS-EVS. Complementary Gaussian Seeding (Co-Seed) constructs the dynamic Gaussian scene; Reliable Depth Calibration (RDC) improves the metric accuracy and multi-view consistency of visual geometry; Surface-Guided Extrapolated Supervision (SurfGuide) generates extrapolated-view RGB-D supervision; and Gaussian Optimization jointly optimizes the scene representation.}
\label{fig:method_overview}
\end{figure*}

\subsection{Extrapolative View Synthesis for Autonomous Driving}

Extrapolative view synthesis generates observations beyond the recorded trajectory and is essential for closed-loop autonomous driving simulation. Existing methods rely on geometric constraints or generative priors. Geometry-based approaches, including LidaRF~\cite{lidarf}, LiDAR-EVS~\cite{lidarevs}, VEGS~\cite{vegs}, AutoSplat~\cite{autosplat}, and FlexDrive~\cite{flexdrive}, exploit LiDAR, structural and depth priors, or occlusion reasoning to improve extrapolated geometry. However, sparse LiDAR coverage and visual-depth errors lead to holes, geometric distortions, and incorrect occlusions under viewpoint displacement. Generative methods, such as SGD~\cite{sgd}, DriveDreamer4D~\cite{drivedreamer4d}, ReconDreamer~\cite{recondreamer}/ReconDreamer++~\cite{recondreamerpp}, FreeSim~\cite{freesim}, StreetCrafter~\cite{streetcrafter}, and FreeGen~\cite{freegen}, leverage generative priors to synthesize unobserved views. Recent hybrid methods such as ExtraGS~\cite{extrags} combine geometric modeling with generative priors for trajectory extrapolation. Nevertheless, achieving reliable EVS remains challenging because existing methods still struggle to provide both trustworthy source geometry and visibility-consistent supervision under large viewpoint displacements. In contrast, ROS-EVS addresses these two sources of unreliability through calibrated source geometry and boundary-preserving, target-view-consistent RGB-D supervision.

\subsection{LiDAR and Visual Geometry Fusion}

LiDAR and visual geometry provide complementary cues for 3D reconstruction. One line of work improves dense visual geometry through continuous depth modeling and sparse metric constraints. CDF-DSR~\cite{cdfdsr}, GIDF~\cite{gidf}, and InfiniDepth~\cite{infinidepth} model continuous depth, while Prompt Depth Anything~\cite{promptdepthanything}, Prior Depth Anything~\cite{priordepthanything}, Midas Touch~\cite{midastouch}, image-adaptive scale fields~\cite{scalefielddepth}, and DriveMVS~\cite{drivemvs} incorporate sparse metric anchors or LiDAR priors to improve metric accuracy and multi-view consistency. Geometry-oriented methods such as PGSR~\cite{pgsr} further improve surface geometry through planar Gaussian representations, unbiased depth rendering, and multi-view regularization.Another line of work directly fuses LiDAR and visual geometry. TCLC-GS~\cite{tclcgs}, DensifyBeforehand~\cite{densifybeforehand}, and Gaussian-LIC2~\cite{gaussianlic2} use visual geometry to complement sparse LiDAR for Gaussian initialization and geometric constraints. These approaches primarily target depth estimation or scene reconstruction. In contrast, we selectively calibrate source geometry and convert it into visibility-consistent off-trajectory supervision, using sampled visual geometry for static backgrounds, multi-frame LiDAR for dynamic objects, and LiDAR residuals with multi-view constraints to calibrate visual depth.

\section{Method}
We present \textbf{R}eliable \textbf{O}ff-Trajectory \textbf{S}upervision for \textbf{E}xtrapolative \textbf{V}iew \textbf{S}ynthesis (\textbf{ROS-EVS}), a unified geometry-to-supervision framework for reliable off-trajectory rendering (Fig.~\ref{fig:method_overview}). Given multi-view RGB and sparse LiDAR, \textbf{R}eliable \textbf{D}epth \textbf{C}alibration (RDC) selectively corrects local depth bias and cross-view inconsistency under symmetric multi-view constraints. \textbf{Co}mplementary Gaussian Seeding (Co-Seed) then complements sparse metric geometry with importance-sampled visual geometry for reliable scene construction. Finally, Surface-Guided Extrapolated Supervision (SurfGuide) preserves depth boundaries and target-view visibility to generate reliable extrapolated-view RGB-D supervision for joint optimization.

\subsection{Complementary Gaussian Seeding (Co-Seed)}
\label{sec:lidar_visual_bootstrapping}

Existing Gaussian initialization methods do not fully exploit the complementary properties of visual and LiDAR geometry. We therefore introduce Complementary Gaussian Seeding (Co-Seed), which leverages dense but non-uniform visual geometry and sparse, metrically accurate LiDAR measurements. Co-Seed assigns geometry sources by scene component, using corrected visual geometry for static backgrounds, object-aligned multi-frame LiDAR for rigid and deformable objects, and canonical SMPL~\cite{smpl} geometry for humans.

For static backgrounds, directly converting all visual points into Gaussians wastes initialization capacity in simple regions while underrepresenting distant and structurally complex areas. We instead adaptively allocate initialization points according to local appearance complexity and depth, favoring regions that require richer geometric representation. Specifically, we remove sky, ego-vehicle, dynamic, and invalid-depth regions and divide each image into $5\times5$ cells. For each cell $b$, normalized edge and texture responses $\hat e_b,\hat\tau_b\in[0,1]$ are combined into an appearance-complexity score:
\begin{equation}
C_b=\omega_e\hat e_b+\omega_\tau\hat\tau_b,
\qquad
\omega_e+\omega_\tau=1,
\label{eq:appearance_complexity}
\end{equation}
where $\omega_e$ and $\omega_\tau$ control their respective contributions.

To further favor distant structures, we incorporate the normalized median log-depth $\hat d_b\in[0,1]$. The depth-aware sampling score is formulated as
\begin{equation}
q_b=
\left[\epsilon+(1-\epsilon)C_b\right]
\frac{1+\beta_d\hat d_b}{1+\beta_d},
\label{eq:sampling_score}
\end{equation}
where $\epsilon$ preserves basic coverage and $\beta_d$ controls depth preference.

Given $n_b$ valid candidates, we select up to $m_{\max}=3$ points per cell by scaling and rounding $q_b$, with the sample count capped by $n_b$. Finally, we preserve spatial diversity and depth boundaries while suppressing cross-view redundancy. Reservoir sampling retains up to $700{,}000$ static points, which are combined with dynamic geometry to form the initial Gaussian scene $\mathcal G_0$.

\subsection{Reliable Depth Calibration (RDC)}
\label{sec:reliable_depth_calibration}

Although LiDAR-conditioned depth recovers the global metric scale, local depth errors and cross-view inconsistencies persist, while global refinement can disturb already accurate regions. We therefore adopt a two-stage localize-then-calibrate strategy: \textit{Unreliable Region Localization} identifies \emph{where} correction is needed based on LiDAR residuals, and \textit{Local Depth Calibration} determines \emph{how} to correct these regions using LiDAR anchors and symmetric multi-view constraints. For frame $t$ and camera $c$, we obtain the initial depth $D^0_{t,c}$ from RGB and sparse LiDAR prompts using InfiniDepth~\cite{infinidepth}.

\subsubsection{Unreliable Region Localization}

We localize unreliable depth regions from LiDAR residuals while preventing cross-surface error propagation. We partition $D^0_{t,c}$ into surface-consistent patches using log-depth and camera-space normals, and aggregate residuals only within the same patch. For each projected LiDAR anchor $(\mathbf u_k,d_k^L)$, we compare its depth with the prediction at $\mathbf u_k$ and define the normalized residual $\rho_k$ and unreliable indicator $\chi_k$ as
\begin{equation}
\rho_k=
\frac{
\left|d_k^L-D^0_{t,c}(\mathbf u_k)\right|
}{
\max\!\left(
\delta_{\mathrm{abs}},
\delta_{\mathrm{rel}}d_k^L
\right)
},
\qquad
\chi_k=\mathbf 1[\rho_k>1],
\label{eq:lidar_depth_residual}
\end{equation}
where $\delta_{\mathrm{abs}}$ and $\delta_{\mathrm{rel}}$ are absolute and relative depth tolerances.

We then aggregate residual evidence only within the same surface patch. Let $\Pi(\mathbf u)$ denote the patch of $\mathbf u$ and $\mathcal N_K^{\Pi(\mathbf u)}(\mathbf u)$ its $K$ nearest LiDAR anchors. Using spacing-aware weights $w_k(\mathbf u)$, we formulate
\begin{equation}
P_{\mathrm{bad}}(\mathbf u)=
\frac{
\displaystyle
\sum_{k\in\mathcal N_K^{\Pi(\mathbf u)}(\mathbf u)}
w_k(\mathbf u)\chi_k
}{
\displaystyle
\sum_{k\in\mathcal N_K^{\Pi(\mathbf u)}(\mathbf u)}
w_k(\mathbf u)
},
\qquad
\mathcal N_K^{\Pi(\mathbf u)}(\mathbf u)\neq\varnothing.
\label{eq:local_unreliability}
\end{equation}
We further apply morphological closing and connected-component filtering to obtain coherent unreliable regions $U_{t,c,r}$ for subsequent calibration.

\subsubsection{Local Depth Calibration}

We selectively correct $U_{t,c,r}$ while preserving the remaining
depth. To obtain symmetric cross-view constraints, we rasterize
adjacent views into a shared virtual camera with averaged centers and intrinsics and a midpoint rotation on $\mathrm{SO}(3)$. We retain
correspondences only when the same virtual ray intersects both
surfaces and exclude dynamic regions.

We model each local log-depth correction with a 2D cubic B-spline.
Let $\mathbf B_{t,c,r}(\mathbf u)$ denote the spline basis and
$\boldsymbol{\alpha}_{t,c,r}$ its coefficients. The correction
field and the resulting calibrated depth are defined as
\begin{equation}
\phi_{t,c,r}(\mathbf u)
=
\mathbf B_{t,c,r}(\mathbf u)^{\mathsf T}
\boldsymbol{\alpha}_{t,c,r},
\label{eq:bspline_correction}
\end{equation}
\begin{equation}
D^{\mathrm{cal}}_{t,c}(\mathbf u)
=
\begin{cases}
D^0_{t,c}(\mathbf u)\exp\!\left[\phi_{t,c,r}(\mathbf u)\right],
& \mathbf u \in U_{t,c,r},\\[3pt]
D^0_{t,c}(\mathbf u),
& \mathbf u \notin U_{t,c,r}.
\end{cases}
\label{eq:calibrated_depth}
\end{equation}
We jointly enforce metric fidelity, multi-view consistency, and local smoothness using LiDAR fidelity $E_L$, symmetric point-to-plane consistency $E_{\mathrm{MV}}$, and B-spline smoothness $E_{\mathrm{sm}}$. For each LiDAR anchor, the desired log-depth correction is defined as $\Delta_k^L=\log\!\left[d_k^L/D^0_{t,c}(\mathbf u_k)\right]$. The joint optimization objective is
\begin{equation}
\boldsymbol{\alpha}^{*}
=
\arg\min_{\boldsymbol{\alpha}}
\left[
\lambda_L E_L(\boldsymbol{\alpha})
+
\lambda_{\mathrm{MV}} E_{\mathrm{MV}}(\boldsymbol{\alpha})
+
\lambda_{\mathrm{sm}} E_{\mathrm{sm}}(\boldsymbol{\alpha})
\right].
\label{eq:calibration_objective}
\end{equation}

We alternate correspondence and local-field updates to obtain $D^{\mathrm{cal}}_{t,c}$ for Co-Seed and SurfGuide.

\begin{table*}[!t]
\centering
\caption{Quantitative comparison of scene reconstruction and temporal view interpolation on the Waymo dataset, averaged across scenes. Cells highlighted in \bestlegend{} and \secondlegend{} denote the best and second-best results, respectively.}
\label{tab:waymo_results}
\footnotesize
\setlength{\tabcolsep}{5.0pt}
\renewcommand{\arraystretch}{1.12}
\begin{tabularx}{\linewidth}{lc*{6}{>{\centering\arraybackslash}X}}
\toprule
\multicolumn{2}{c}{}
& \multicolumn{3}{c}{Scene Reconstruction (PSNR$\uparrow$)}
& \multicolumn{3}{c}{Temporal View Interpolation (PSNR$\uparrow$)} \\
\cmidrule(lr){3-5}\cmidrule(lr){6-8}
Methods & Venue
& Full Image & Human & Vehicle
& Full Image & Human & Vehicle \\
\midrule
Street Gaussians~\cite{streetgaussians}
& ECCV 2024
& 31.7925 & 23.1420 & 28.0053
& 30.9393 & 22.0889 & 26.5694 \\
PVG~\cite{pvg}
& IJCV 2026
& 33.7388 & 25.5600 & 26.0024
& 31.0861 & 22.1731 & 22.9167 \\
B{\'e}zierGS~\cite{beziergs}
& ICCV 2025
& 29.2970 & 22.9701 & 24.8825
& 27.9855 & 21.8187 & 23.5147 \\
OmniRe~\cite{omnire}
& ICLR 2025
& \second{34.3697} & \second{27.9757} & 28.7597
& \second{32.6437} & \second{24.2560} & 27.4545 \\
SplatAD~\cite{splatad}
& CVPR 2025
& 29.8017 & 17.2281 & \best{28.9522}
& 29.2771 & 16.8282 & \best{27.8341} \\
\midrule
Ours
& --
& \best{34.5183} & \best{28.0114} & \second{28.9090}
& \best{32.7654} & \best{24.2569} & \second{27.5752} \\
\bottomrule
\end{tabularx}%
\end{table*}

\begin{table*}[!t]
\centering
\caption{Observed-view reconstruction and extrapolative view synthesis on the synchronized five-scene CARLA benchmark, both evaluated using full-image PSNR.}
\label{tab:carla_reconstruction}
\footnotesize
\setlength{\tabcolsep}{5.0pt}
\renewcommand{\arraystretch}{1.12}
\begin{tabularx}{\linewidth}{l*{7}{>{\centering\arraybackslash}X}}
\toprule
\multicolumn{1}{c}{}
& Scene Reconstruction
& \multicolumn{6}{c}{Extrapolative View Synthesis (PSNR$\uparrow$)} \\
\cmidrule(lr){2-2}\cmidrule(lr){3-8}
Methods
& Full PSNR$\uparrow$
& Right 3 m & Right 2 m & Right 1 m
& Left 1 m & Left 2 m & Left 3 m \\
\midrule
Street Gaussians~\cite{streetgaussians}
& 33.2198
& 24.2629 & 25.7796 & \second{27.8202}
& 27.6850 & 25.5480 & 24.0188 \\
PVG~\cite{pvg}
& 33.0934
& 20.1067 & 21.7941 & 24.0949
& 24.1505 & 22.0530 & 20.6483 \\
OmniRe~\cite{omnire}
& 33.9039
& 23.3846 & 25.1506 & 27.4840
& 27.1284 & 24.8572 & 23.2044 \\
SplatAD~\cite{splatad}
& \second{34.0071}
& \second{24.5131} & \second{25.9654} & 27.7552
& \second{27.7304} & \second{25.8488} & \second{24.3840} \\
\midrule
Ours
& \best{34.1150}
& \best{24.5955} & \best{26.3346} & \best{28.6083}
& \best{28.4156} & \best{26.2182} & \best{24.5025} \\
\bottomrule
\end{tabularx}
\end{table*}

\subsection{Surface-Guided Extrapolated Supervision (SurfGuide)}
\label{sec:extrapolated_supervision}
Existing reprojection methods do not explicitly preserve surface boundaries or re-evaluate visibility after viewpoint displacement, leading to fragmented surfaces, foreground--background leakage, and incorrect occlusions. We address these limitations with Surface-Guided Extrapolated Supervision (SurfGuide), which lifts calibrated depth into boundary-preserving surfaces and performs target-view visibility reasoning before generating off-trajectory RGB-D supervision.

For time $t$ and camera $c$, we back-project $D^{\mathrm{cal}}_{t,c}$ with the observed RGB image to construct a colored triangulated surface $\mathcal{T}_{t,c}$. We remove invalid, sky, and ego-vehicle faces, reject triangles crossing large depth discontinuities, and separate static and dynamic surfaces with object masks to prevent erroneous foreground--background connections.

For each shifted target view, we rasterize the candidate surfaces and retain the nearest visible triangle $f^\ast(\mathbf p)$ along each target ray. Let $\gamma_i(\mathbf p)$ denote the perspective-correct barycentric weight, $\mathbf c_i$ the vertex color, and $z_i^s$ the corresponding target-view depth for direction $s\in\{-,+\}$. We jointly render RGB and depth from the same visible surface, formulated as
\begin{equation}
\begin{aligned}
\widetilde{\mathbf I}^{\,s}_{t,c}(\mathbf p)
&=
\sum_{i\in f^\ast(\mathbf p)}
\gamma_i(\mathbf p)\mathbf c_i,\\
\widetilde D^{\,s}_{t,c}(\mathbf p)
&=
\sum_{i\in f^\ast(\mathbf p)}
\gamma_i(\mathbf p)z_i^s.
\end{aligned}
\label{eq:joint_rgbd_rasterization}
\end{equation}
Shared visibility reasoning avoids cross-surface interpolation, keeping RGB-D supervision geometrically consistent.

We further exploit complementary coverage from the three input cameras: the associated camera contributes both static and dynamic geometry, while neighboring cameras supplement only static regions to avoid duplicated dynamic objects. With fixed intrinsics and orientation, we sample bilateral lateral offsets of $0.5$, $1.0$, $1.5$, and $2.0$~m.

Finally, we construct the extrapolated-view supervision as
\begin{equation}
S^s_{t,c}
=
\left(
\widetilde{\mathbf I}^{\,s}_{t,c},
\widetilde D^{\,s}_{t,c},
M^s_{t,c}
\right),
\qquad s\in\{-,+\},
\label{eq:extrapolated_supervision}
\end{equation}
where $M^s_{t,c}$ retains only visibility-consistent pixels and masks out-of-view projections, invalid depths, rejected boundary connections, and unresolved occlusion holes. These rendered targets provide bidirectional supervision for the Gaussian optimization in Sec.~\ref{sec:extrapolation_optimization}.

\subsection{Gaussian Optimization}
\label{sec:extrapolation_optimization}

Co-Seed and RDC establish reliable scene geometry, while SurfGuide provides visibility-consistent RGB-D supervision beyond the recorded trajectory. The remaining challenge is to exploit these extrapolated-view references without destabilizing reconstruction on observed views. We therefore adopt a staged joint optimization strategy: we first establish a stable Gaussian representation from observed views and then introduce bidirectional extrapolated-view supervision for off-trajectory geometric refinement. The overall objective is formulated as
\begin{equation}
\mathcal L
=
\mathcal L_{\mathrm{cam}}
+
\mathcal L_{\mathrm{shift}}
+
\mathcal L_{\mathrm{reg}},
\label{eq:training_objective}
\end{equation}
where $\mathcal L_{\mathrm{cam}}$ combines RGB and inverse-depth supervision on observed views, and $\mathcal L_{\mathrm{reg}}$ denotes the standard scene regularization terms.

For the two lateral shift directions $s\in\{-,+\}$, we apply the SurfGuide-generated supervision only to valid pixels indicated by $M^s_{t,c}$. The extrapolated-view loss is formulated as
\begin{equation}
\mathcal L_{\mathrm{shift}}
=
\frac{1}{2}
\sum_{s\in\{-,+\}}
\left[
\lambda_I\mathcal L_{\mathrm{RGB}}^s
+
\lambda_D\mathcal L_{\mathrm{inv}}^s
\right],
\label{eq:masked_shift_loss}
\end{equation}
where $\mathcal L_{\mathrm{RGB}}^s$ and $\mathcal L_{\mathrm{inv}}^s$ are the masked RGB and inverse-depth losses for direction $s$, and $\lambda_I$ and $\lambda_D$ control their respective contributions.

Specifically, we optimize the model using only observed views for the first $500$ steps and subsequently activate bidirectional extrapolated-view supervision. We jointly accumulate gradients from both view types, but restrict Gaussian densification and pruning to observed-view statistics. In this way, extrapolated-view supervision refines off-trajectory geometry without directly controlling Gaussian topology, preserving stable observed-view reconstruction.

\section{Experiments}
We evaluate ROS-EVS on Waymo for observed-view reconstruction, temporal view interpolation, and qualitative off-trajectory rendering, and on CARLA for quantitative observed-view reconstruction and lateral extrapolation using synchronized target-view ground truth.

\begin{figure*}[!t]
\centering
\includegraphics[width=\textwidth]{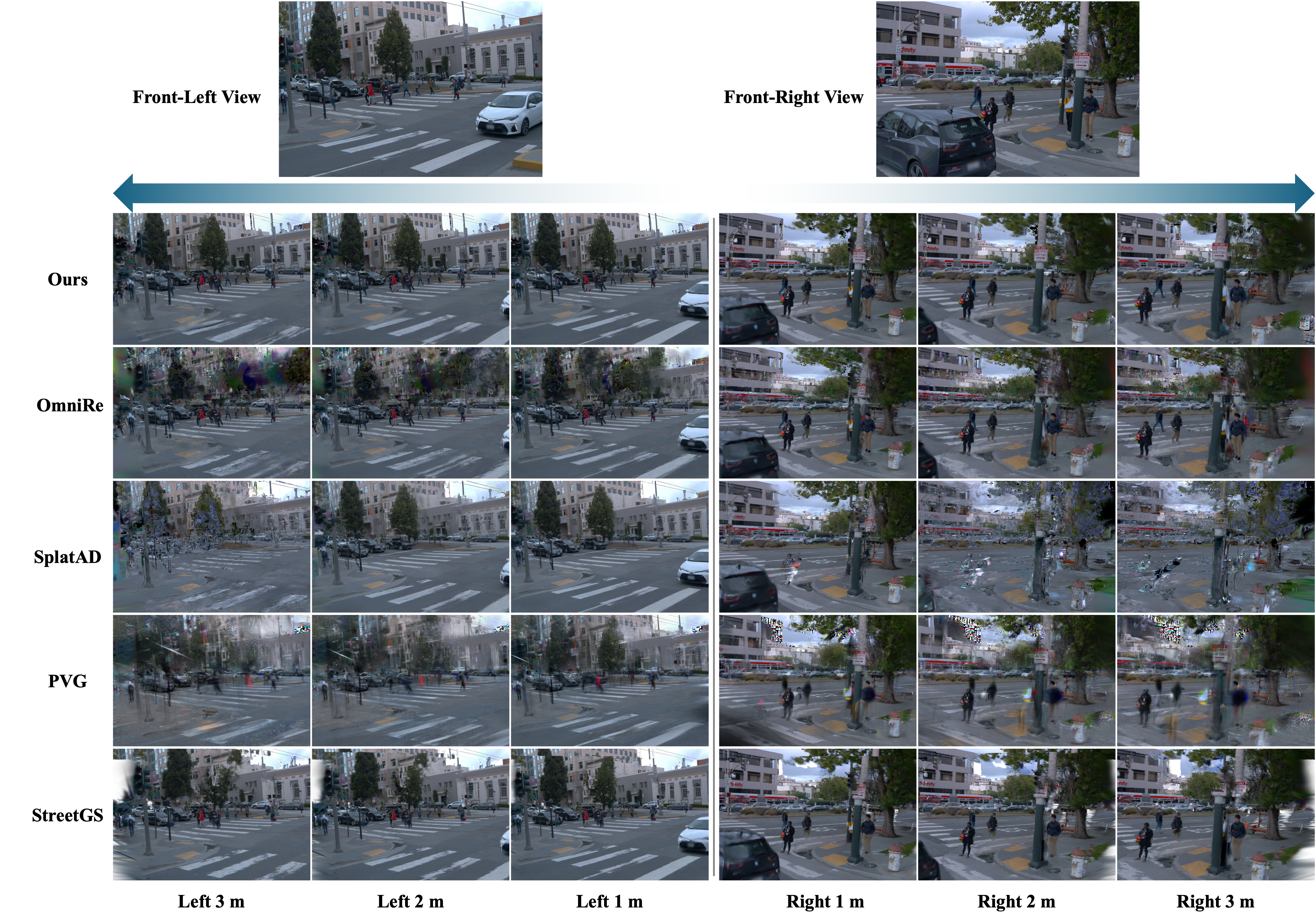}
\caption{Qualitative comparison of lateral extrapolation on Waymo scene 114, frame 70. The top row shows the captured left and right views. The remaining rows compare our method with OmniRe, SplatAD, PVG, and Street Gaussians (StreetGS) at lateral offsets of 1--3 m.}
\label{fig:waymo_lateral_qualitative}
\end{figure*}

\subsection{Experimental Setup}
\subsubsection{Datasets and Protocols}
We evaluate ROS-EVS on the Waymo Open Dataset~\cite{waymo} and CARLA~\cite{carla}. All methods use the Front, Front Left, and Front Right cameras at $640\times960$ resolution. We evaluate observed-view reconstruction and lateral extrapolation on both datasets, together with temporal view interpolation on Waymo, where held-out timestamps are used for evaluation. For Waymo, we follow the same eight highly complex dynamic scenes selected by OmniRe~\cite{omnire}, which contain not only typical vehicles but also diverse dynamic actors such as pedestrians and cyclists. The same segments are used for all compared methods.

Since real-world datasets lack ground-truth observations beyond recorded trajectories, we additionally construct a synchronized five-scene CARLA benchmark to quantitatively evaluate extrapolation. For each scene, target views are collected at lateral offsets of $1$, $2$, and $3$~m while preserving camera intrinsics and orientation. These held-out target views are excluded from training and provide controlled ground truth under increasing viewpoint displacement.

\subsubsection{Evaluation and Baselines}
For Waymo observed-view reconstruction and temporal view interpolation, we report PSNR over the full image and within the human and vehicle regions. Since Waymo lacks ground truth at off-trajectory target views, we emphasize qualitative comparisons of geometry, boundaries, and occlusions, while CARLA reconstruction and extrapolation are evaluated using full-image PSNR. Metrics are averaged within each scene and then equally across scenes.

Under these unified protocols, we compare with publicly reproducible dynamic-scene 3DGS baselines, including Street Gaussians~\cite{streetgaussians}, PVG~\cite{pvg}, OmniRe~\cite{omnire}, and SplatAD~\cite{splatad}. SplatAD jointly models camera and LiDAR observations using 3D Gaussian splatting. Recent EVS methods without complete public training pipelines are discussed in Sec.~\ref{sec:related_work} but are excluded from direct quantitative comparison to maintain reproducibility and protocol consistency. All evaluated methods use matched data splits and evaluation settings.

\subsubsection{Implementation Details}
Each depth estimate uses up to $1{,}500$ camera-$z$-buffered LiDAR prompts. For RDC, we set $\delta_{\mathrm{abs}}=0.25\,\mathrm{m}$, $\delta_{\mathrm{rel}}=0.05$, and $K=8$; regions with $P_{\mathrm{bad}}>0.6$ undergo two-pixel closing and must contain at least five erroneous points and span at least $0.5\,\mathrm{m}^2$. The B-spline spacing is 8 pixels, $(\lambda_L,\lambda_{\mathrm{MV}},\lambda_{\mathrm{sm}})=(1,1,5)$, the correction range is $0.8$--$1.2$, with four correspondence updates. For Co-Seed, we use $5\times5$ cells with $\epsilon=0.2$, $\beta_d=0.5$, and $m_{\max}=3$, retaining up to $700{,}000$ static points. SurfGuide samples bilateral offsets of $0.5$--$2.0\,\mathrm{m}$. Observed-view RGB L1, SSIM, and inverse-depth weights are $0.8$, $0.2$, and $0.1$, while extrapolated-view RGB and inverse-depth losses each use a weight of $0.1$ and are activated after 500 steps.

\begin{table*}[!t]
\centering
\caption{Ablation study on Co-Seed, RDC, and SurfGuide. Full-image PSNR is reported for observed-view reconstruction and lateral extrapolation on the same CARLA scenes.}
\label{tab:ablation_stages}
\footnotesize
\setlength{\tabcolsep}{3.0pt}
\renewcommand{\arraystretch}{1.12}
\begin{tabularx}{\linewidth}{lccc*{7}{>{\centering\arraybackslash}X}}
\toprule
\multicolumn{1}{c}{} & \multicolumn{3}{c}{Components} & Reconstruction & \multicolumn{6}{c}{Extrapolative View Synthesis (PSNR$\uparrow$)} \\
\cmidrule(lr){2-4}\cmidrule(lr){5-5}\cmidrule(lr){6-11}
Variant & Co-Seed & RDC & SurfGuide & Full PSNR$\uparrow$ & Left 3 m & Left 2 m & Left 1 m
& Right 1 m & Right 2 m & Right 3 m \\
\midrule
V0 & \ding{55} & \ding{55} & \ding{55} & 33.9039 & 23.2044 & 24.8572 & 27.1284 & 27.4840 & 25.1506 & 23.3846 \\
V1 & \ding{51} & \ding{55} & \ding{55} & \second{34.1394} & \second{23.6821} & \second{25.3256} & \second{27.6409} & \second{27.9324} & \second{25.5903} & \second{23.8208} \\
V2 & \ding{51} & \ding{51} & \ding{55} & \best{34.1463} & 23.6107 & 25.2731 & 27.6388 & 27.9095 & 25.5475 & 23.7557 \\
V3 & \ding{51} & \ding{51} & \ding{51} & 34.1150 & \best{24.5025} & \best{26.2182} & \best{28.4156} & \best{28.6083} & \best{26.3346} & \best{24.5955} \\
\bottomrule
\end{tabularx}
\end{table*}

\subsection{Observed-View Reconstruction and Temporal View Interpolation}

\subsubsection{Observed-View Reconstruction}
As reported in Table~\ref{tab:waymo_results}, ROS-EVS achieves the strongest overall observed-view reconstruction performance on Waymo, ranking first in both full-image and human-region PSNR. It reaches $34.52$~dB full-image PSNR, outperforming OmniRe by $0.15$~dB, while maintaining highly competitive vehicle-region quality at $28.91$~dB. Notably, although ROS-EVS is designed primarily for off-trajectory extrapolation, it still improves reconstruction on observed views, demonstrating that the proposed geometry and supervision designs enhance extrapolation without sacrificing in-distribution fidelity.

\subsubsection{Temporal View Interpolation}
The same trend extends to unseen timestamps. ROS-EVS again achieves the highest full-image and human-region PSNR for temporal view interpolation, with full-image PSNR exceeding OmniRe by approximately $0.12$~dB while retaining competitive vehicle-region performance. These consistent gains across both observed and temporally held-out views indicate that the benefits of the improved geometry extend beyond the training observations to unobserved frames while preserving dynamic-scene fidelity.

\subsection{Out-of-Manifold Extrapolation}

\subsubsection{Quantitative Extrapolation}

As reported in Table~\ref{tab:carla_reconstruction}, ROS-EVS ranks first at all six direction--distance settings on CARLA. Our method achieves direction-averaged PSNR values of $28.51$, $26.28$, and $24.55$~dB at $1$, $2$, and $3$~m, outperforming the strongest evaluated baselines by $0.76$, $0.37$, and $0.10$~dB, respectively. Importantly, these gains do not compromise observed-view quality: ROS-EVS also achieves the highest reconstruction PSNR of $34.12$~dB, exceeding SplatAD and OmniRe by $0.11$ and $0.21$~dB. These results demonstrate improved off-trajectory rendering while preserving strong in-distribution reconstruction.

\subsubsection{Robustness Across Lateral Offsets}

ROS-EVS maintains the highest direction-averaged PSNR from $1$ to $3$~m. Notably, the $3$~m setting exceeds the maximum $2$~m offset used for training supervision, yet ROS-EVS achieves the best performance among all evaluated baselines. This demonstrates generalization beyond the supervised displacement range and robust rendering under larger viewpoint shifts.

\subsection{Qualitative Off-Trajectory Rendering}

Fig.~\ref{fig:waymo_lateral_qualitative} presents qualitative comparisons on real-world Waymo scenes under bilateral lateral offsets of $1$--$3$~m. ROS-EVS consistently preserves coherent object geometry, clear structural boundaries, and stable scene layout across both extrapolation directions and increasing viewpoint shifts. The advantage becomes more evident at larger offsets, where our renderings maintain plausible object shapes and background structures despite substantial deviation from the recorded trajectory. Together with the CARLA results, these comparisons demonstrate the strong geometric stability and extrapolation robustness of ROS-EVS under challenging off-trajectory viewpoints.

\subsection{Ablation Study}

As reported in Table~\ref{tab:ablation_stages}, the three components play complementary roles: Co-Seed strengthens scene initialization, RDC improves geometric calibration, and SurfGuide converts calibrated geometry into effective extrapolated-view supervision.

Co-Seed (V1) improves reconstruction PSNR from $33.90$ to $34.14$~dB and increases extrapolation PSNR by $0.44$--$0.51$~dB across all direction--distance settings. RDC (V2) further improves reconstruction to $34.15$~dB while retaining substantial extrapolation gains over the baseline and providing calibrated geometry for subsequent supervision. SurfGuide (V3) delivers the largest incremental gain, improving extrapolation PSNR by another $0.70$--$0.95$~dB over V2 through boundary-preserving, visibility-consistent RGB-D supervision.

With all components enabled, ROS-EVS achieves the best performance at every direction--distance setting, outperforming the baseline by $1.12$--$1.36$~dB while maintaining strong observed-view reconstruction. These results demonstrate the complementary benefits of scene initialization, geometric calibration, and reliable extrapolated-view supervision.

\section{Conclusion}
In this paper, we demonstrate that the severe geometric degradation beyond recorded trajectories can be effectively mitigated by jointly improving scene geometry and extrapolated-view supervision. ROS-EVS combines complementary Gaussian seeding, selective depth calibration, and surface-guided extrapolated supervision to reduce incomplete geometry, depth inconsistency, and visibility errors under viewpoint displacement. Experiments on Waymo and CARLA confirm state-of-the-art (SOTA) extrapolation performance among publicly reproducible reconstruction baselines while preserving observed-view reconstruction quality. These results validate the effectiveness of ROS-EVS in providing reliable off-trajectory supervision for robust extrapolative view synthesis.

\textbf{Limitation.} ROS-EVS remains under-constrained in newly disoccluded regions unseen in the input views, where geometry is inherently ambiguous. Future work will explore uncertainty-aware, multi-hypothesis 3D completion, using generative priors to infer plausible hidden geometry while preserving observed geometry as a hard constraint.



\end{document}